# eStrobe-Stereo: Automated Spatiotemporal Calibration of Stereo Event Cameras Using a Composite Stroboscopic Target

Changchun Liao, Rui Chen, Xu Cao, and Lihua Zhu[*]

*Nanjing University of Science and Technology, Nanjing, China*

**Corresponding author: zhulihua@njust.edu.cn*

Abstract—Periodically blinking dots generate events even when stationary, but their periodicity can produce several correlation peaks of nearly equal height, making the clock offset between two cameras ambiguous. We present eStrobe-Stereo, an offline method for calibrating stereo event cameras without hardware synchronization. A composite stroboscopic target combines blinking dots for geometric measurements with full-screen white flashes at nonuniform intervals for a shared time reference. Before matching features across views, we estimate the clock offset by normalized cross-correlation (NCC) of the event density sequences. We then select monocular observations based on residuals and pose diversity and screen stereo pairs by cross-projection error. The operator moves the target within the common field of view and may pause at any pose. No prescribed trajectory or manual frame selection is required. In three 60 s recordings, the gaps between the dominant and strongest distant NCC peaks were 0.008 for dots alone, 0.340 with uniformly spaced flashes, and 0.507 with nonuniformly spaced flashes. When we injected offsets of +1779 and −1779 ms separately into one recording at 100 lux, the error in the recovered shift was 0 ms in both trials at 1 ms resolution. The method selected 50 distinct stereo pairs in each of three recordings at 10, 100, and 3000 lux. Stereo root-mean-square reprojection errors ranged from 0.593 to 0.840 px. For an independent two-dot target with a center spacing of 275.56 mm, the relative biases in mean reconstructed spacing were −0.717% at 10 lux and −0.459% at 100 lux.

## I. INTRODUCTION

Event cameras are asynchronous vision sensors inspired by the biological retina. Conventional cameras capture full intensity images at regular intervals. In an event camera, each pixel independently monitors changes in local log intensity and emits an event only when the change exceeds a preset contrast threshold. Each event encodes the pixel coordinates, a timestamp with microsecond resolution, and the polarity of the change [1]. High temporal resolution, wide dynamic range, and low redundancy when scene changes are sparse make event cameras well suited to tracking fast objects in 3D and measuring highly dynamic scenes. Accurate 3D measurements require precise calibration of both camera intrinsics and the relative pose of the stereo pair.

Conventional camera calibration typically uses a checkerboard or dot grid of known dimensions. Sharp images acquired at different poses establish correspondences between 2D image points and 3D object points. Holding the target still reduces motion blur and improves localization. Under constant illumination, however, a stationary printed target generates few sustained events [2]. Operators typically move the target so that its edges sweep across pixels. Faster motion increases feature displacement within a finite observation window. Sustained event generation thus requires relative motion, whereas accurate localization favors minimal motion during observation.

Target motion also introduces a synchronization problem in stereo calibration. Without a synchronization cable or an external trigger, the cameras run on independent clocks. Sequential software commands or manual starts can introduce offsets ranging from milliseconds to seconds [3]. Observations with identical timestamps may therefore capture different target poses. For a given offset, faster motion generally increases the spatial discrepancy. Motion introduced to generate events thus complicates stereo association.

One approach is to estimate the clock offset from the target’s trajectory. Several methods calibrate event cameras by tracking spatiotemporal features of moving targets [4], [5]. In particular, eKalibr-Stereo [5] jointly optimizes stereo extrinsics and clock offset using a continuous-time trajectory model. Long pauses, intermittent motion, or a large initial offset can leave too little shared motion for cross-view association. Methods initialized from poses observed in both views face a circular dependency. Accurate spatial pairing requires temporal alignment, while estimating the offset from shared motion requires reliable spatial correspondences.

Other approaches recover calibration features through intensity reconstruction [6], [7] or active light-emitting targets [8]–[11]. Active targets modulate their brightness so that even a stationary target provides persistent geometric features. This raises a question for stereo calibration. Can the intensity changes observed by both cameras also establish a shared time reference?

A fixed-frequency light source provides a common timing signal, but its phase repeats. When the initial offset spans several periods, phase alone cannot identify whether the two cameras recorded the same physical cycle. The challenge is to provide continuous geometric features together with a timing signal that resolves large offsets between free-running cameras.

We propose eStrobe-Stereo, an automated offline method for spatiotemporal calibration of stereo event cameras. As Fig. 1 illustrates, a single display provides both spatial and temporal references. A periodically blinking dot array supplies persistent geometric features. Full-screen flashes at nonuniform intervals supply a common timing signal, allowing us to estimate the clock offset before establishing spatial correspondences.

This design decouples feature generation from mechanical motion and allows temporal alignment without cross-view feature matching. To obtain diverse poses, the operator varies the position and tilt of the target within the common field of view. The operator can pause at different poses and need not follow a prescribed trajectory.

Furthermore, longer pauses yield more same-pose observations, but repeated dot detections in adjacent windows may not add new geometric constraints on intrinsics. We design a method to select complementary observations from one recording and limit repeated-observation weights in stereo pairing. Here, automation denotes the post-recording procedure, which requires neither manual frame selection nor manual feature association.

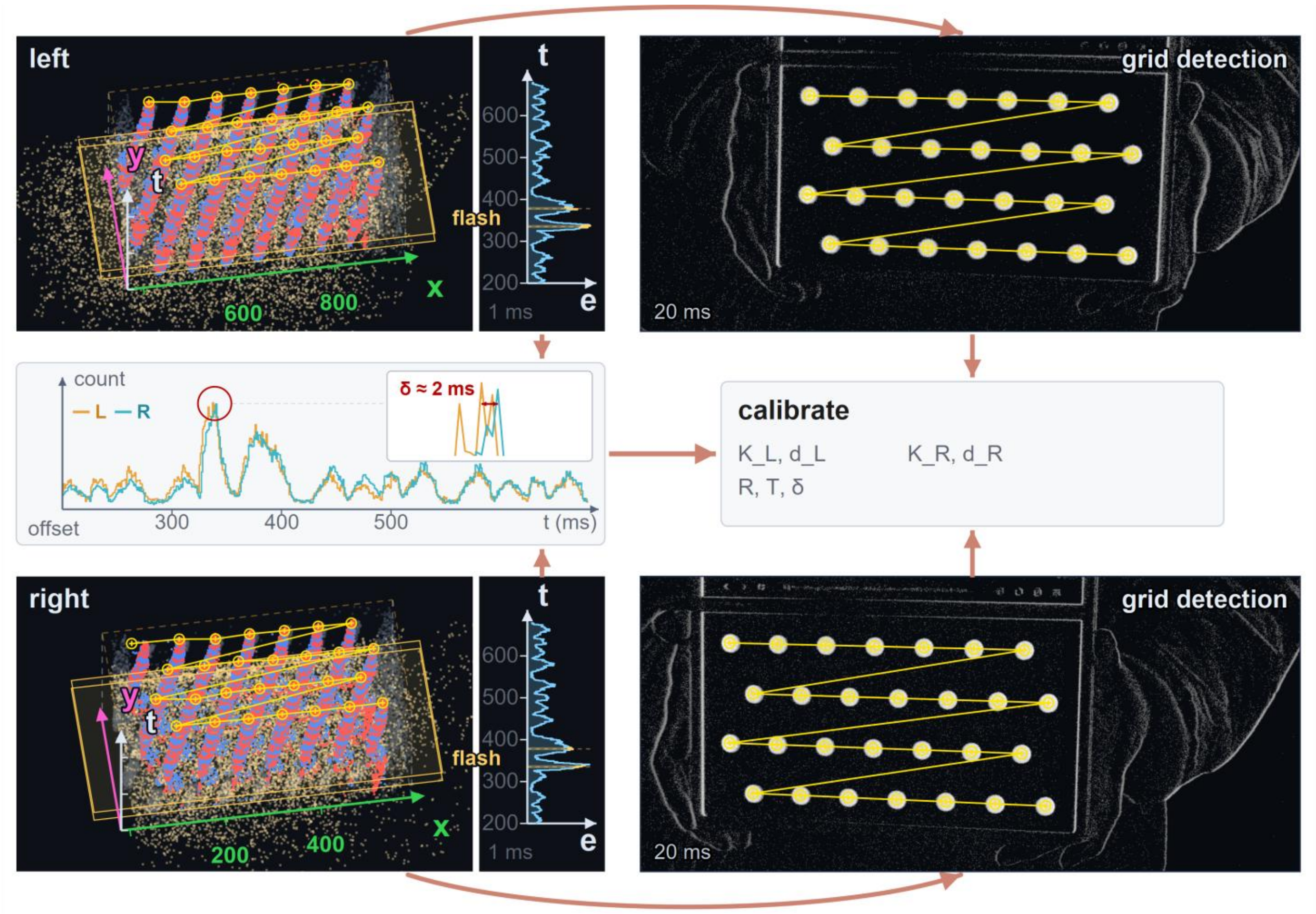

*Fig. 1. Overview of eStrobe-Stereo. The left column shows event clouds (x, y, t) from both cameras over the same 480 ms window. Yellow points mark detected dot centers and two yellow planes mark flash times. Each cloud is accompanied by its event rate in 1 ms bins. The center panel overlays the rates on a common time axis. The circled flash peaks, magnified fivefold in the inset, differ by $\delta = 2$ ms. The right column shows the 28-point grids detected in 20 ms accumulations and the intrinsics, relative pose, and clock offset estimated from one continuous recording.*

We make three contributions.

1) We design a composite stroboscopic target for geometric measurement and temporal alignment. Periodically blinking dots generate events during pauses. Superimposed full-screen white flashes at nonuniform intervals reduce ambiguity across cycles.

2) We estimate the clock offset independently from a shared optical signal. For each candidate offset, we compute the NCC of the event density sequences over their overlap. Alignment precedes cross-view dot matching and requires no continuous trajectory tracking.

3) We introduce a two-stage geometric screening procedure for repeated observations during pauses. Monocular selection balances residuals and pose diversity and repeats selection over a larger candidate set when constraints are weak. Stereo screening uses cross-projection error and allows each right-camera window at most one vote per extrinsic hypothesis.

## II. RELATED WORK

### *2.1 Feature Extraction and Calibration Targets for Event Cameras*

Event camera calibration methods fall into three groups according to how they generate and extract features. Each involves different trade-offs among temporal resolution, dependence on motion, and hardware complexity.

The first group reconstructs grayscale images from asynchronous events and applies conventional calibration algorithms. Recurrent convolutional networks such as E2VID [6] and its variant SPADE-E2VID [7], which uses spatially adaptive denormalization, reconstruct video suitable for standard checkerboard or dot-grid detectors [8]. Reconstruction enables reuse of existing algorithms but limits temporal sampling. For example, events in a 20 ms window are integrated into a single image at the chosen frame rate. Estimators operating solely on reconstructed frames have limited access to individual timestamps within the window [6], [7]. Reconstruction artifacts can also affect corner localization.

The second group extracts spatiotemporal features directly from events, preserving millisecond to microsecond timestamps. E-Calib [12] clusters events in 3D space–time using DBSCAN and fits cylinders to locate asymmetric grid centers. It reports reprojection errors of $0.16$ px and $0.52$ px on DAVIS346 and DVXplorer, respectively. eKalibr [4] estimates normal flow from raw events and combines flow clustering with contour matching to locate moving grids. EF-Calib [13] uses a dot target with a reference cross and block-based connected-component labeling (BBDT). After observing that event rates near stationary checkerboard corners approach zero, corner2tag [2] introduced an event-based corner refinement operator. For detectors that rely on target motion, speed, local contrast, and window length affect feature availability. Continuous-time trajectory fitting also depends on reliable association between adjacent event clusters. Occlusions or pauses can interrupt observations of moving dots and reduce temporal coverage.

The third group uses active or stroboscopic targets that remain visible at rest. Muglikar et al. [8] tested LEDs blinking at $500$ Hz in a $5 \times 5$ array. Dominguez-Morales et al. [9] calibrated a stereo DVS rig with a custom LED board. The handheld eWand [11] uses three microcontroller-triggered LEDs. Cai et al. [10] extracted periodic target features in the Fourier domain. Blinking patterns have also supported joint geometric and temporal calibration of conventional cameras [14]. Two issues arise in stereo applications. First, emitter aperture, optical bloom, and display refresh can limit localization accuracy. Across four event sensors, Muglikar et al. [8] compared a blinking LED board, a $60$ Hz LCD, and a printed checkerboard viewed through reconstructed grayscale images. The LED board yielded the largest reprojection errors. On half the sensors, the LCD roughly doubled the error or led to convergence failure. Second, when a dot array blinks at a single frequency such as $500$ Hz or $50$ Hz without nonuniform timing cues, phase alone cannot resolve large offsets in a free-running stereo rig.

### *2.2 Spatiotemporal Calibration of Stereo Event Cameras*

Joint multisensor calibration commonly builds on continuous-time batch estimation [15]. A weighted sum of temporal basis functions represents sensor motion, and a single objective determines the trajectory weights and sensor extrinsics. Kalibr [16] introduced uniform B-spline trajectories for visual–inertial and multicamera systems, jointly estimating spatial transformations and intersensor time offsets. Subsequent work extended this framework to rolling-shutter cameras [17]. The offset shifts the sampling times along a common trajectory. Its identifiability depends on temporal overlap, motion excitation, and trajectory constraints.

Adaptations to event cameras vary with the sensor configuration. E-Calib [12] estimates monocular intrinsics and leaves stereo calibration to future work. EF-Calib [13] and the dynamic method of Hu et al. [18] address hybrid event–frame systems. EF-Calib jointly optimizes extrinsics and small injected offsets of $\pm 2.5$ ms and $\pm 5$ ms using continuous-time trajectories. Hu et al. match heterogeneous features in sliding windows and refine poses with a pose graph, with measured offsets concentrated around $0 \sim -3$ ms. eWand [11] uses synchronization cables to lock the microcontroller and cameras to a common physical clock.

eKalibr-Stereo [5] generates events by moving a passive asymmetric dot grid, fills trajectory gaps using motion priors, and jointly refines extrinsics and offset in continuous time. For offsets of 10, 20, 50, and 100 ms injected into hardware-synchronized DAVIS346 stereo data, it reports absolute biases of 0.02–0.07 ms and standard deviations of 0.195–0.196 ms [5].

Trajectory methods constrain the offset through observations of shared motion. Our method uses shared intensity changes and permits pauses. Stationary dots remain observable, although intrinsic calibration still requires multiple poses. Differences in sensors, targets, and evaluation protocols preclude direct accuracy rankings.

### *2.3 Clock Offset Estimation for Stereo Event Cameras*

Hardware synchronization establishes a common time base during acquisition through a cable or an external trigger [5], [11], eliminating the unknown offset. Cabling can be difficult in wide-baseline field deployments or compact systems with separate camera modules.

Software methods follow two main approaches. The first embeds offset estimation in continuous-time trajectory optimization [5], [16], [13]. It requires continuous target motion within both fields of view and can depend heavily on a closed-form initialization from paired poses [5]. The second recovers offsets directly from event statistics or geometry. Li et al. [19] minimized differences between event density distributions and reported synchronization errors below $10$ ms without hardware synchronization. Xing et al. [3] observed that offsets in asynchronous wide-baseline systems can vary by hundreds of milliseconds or even seconds and searched over $[-1\ \mathrm{s}, +1\ \mathrm{s}]$. Their subsequent EventSync method [20] uses epipolar constraints from a single moving object to synchronize wide-baseline event cameras to millisecond precision and estimate relative orientation without a calibration target.

Prior evaluations applied known shifts of $\pm 2.5 \sim 5$ ms [13] or $10 \sim 100$ ms [5] to one stream from physically synchronized cameras and tested recovery within the optimizer’s convergence region. These tests quantify errors over the injected ranges but leave open how second-scale startup offsets affect initial spatial pairing. When cameras start manually or from independent processes, a delay of several seconds can invalidate nearest-timestamp matches. A search spanning only tens of milliseconds may miss the true offset entirely. We therefore estimate the offset before establishing spatial correspondences and use corrected timestamps to form candidate pairs.

We consider two free-running event cameras. Offset estimation uses only event densities. We detect spatial features in independent windows and select complementary poses across the recording to avoid overweighting pauses. Table I compares observation conditions and evaluation protocols.

TABLE I. Comparison of calibration methods. Our results cover the three illuminance levels and the 1779 ms shift experiment in Section IV. A dash indicates an unaddressed or unreported item. Hu et al. [18] and eWand [11] address hybrid event–frame systems.

| Criterion | **eKalibr-Stereo [5]** | **E-Calib [12]** | **EF-Calib [13]** | Ours (eStrobe-Stereo) |
| --- | --- | --- | --- | --- |
| Target | Printed asymmetric grid, 50 mm pitch | Printed dot grid | Printed grid with reference cross | 30 Hz dots and full-screen flashes with 200/400/600 ms waits |
| Motion and event generation | Handheld motion, 15 recordings of 30 s | — | Manual motion in shared field of view | Active blinking, pauses allowed, no prescribed path or manual selection |
| Clock setup | Synchronized DAVIS346 pair | N/A (monocular) | Event–frame pair, trajectory-based estimation | Free-running clocks, no cable or trigger |
| Offsets tested | Injected 10/20/50/100 ms | None | Injected ±2.5 and ±5 ms | Search from −5 to +2 s, 1779 ms shift recovered with 0 ms incremental error |
| Screening | Trajectory and reprojection constraints | Spatiotemporal clustering (extraction only) | BBDT clustering (extraction only) | Homography test, quality weighting, one vote per right window |
| Intrinsics | Fixed after precalibration | Estimated (monocular) | Estimated | Staged selection, fixed in stereo refinement |
| Reported metrics (protocols differ) | Bias 0.02–0.07 ms, $\sigma \approx 0.20$ ms | 0.16 px (DAVIS346) | No separate results | Offsets +6/+2/+4 ms, monocular 0.320–0.475 px, stereo 0.593–0.840 px |

## III. METHOD

### *3.1 System Model, Event Generation, and Composite Stroboscopic Target*

The rigid stereo rig comprises left and right event cameras, denoted by $L$ and $R$. Each timestamps events using its own free-running onboard clock, with no synchronization cable or shared external trigger. Separate commands or sequential manual starts introduce a clock offset $\delta$ that we assume remains approximately constant over a short recording.

$$\delta = t_R - t_L,$$

Here, $t_L$ and $t_R$ are the timestamps assigned to the same physical instant by the left and right cameras, respectively. Under this convention, $\delta > 0$ means the right clock is ahead because recording started earlier on the right. If the right camera starts $1.8$ s later, then $\delta \approx -1.8$ s. During acquisition, the operator varies the target position and orientation while keeping the entire grid visible to both cameras. From the two raw streams of one continuous recording, we automatically estimate the left intrinsic matrix $K_L$ and distortion coefficients $d_L$, their right-camera counterparts $K_R$ and $d_R$, the relative rotation $R \in \mathrm{SO}(3)$ and translation $T \in \mathbb{R}^3$ (baseline $b = \| T \|_2$), and the clock offset $\delta$. We estimate the offset directly from event densities, calibrate each camera independently, and use corrected timestamps to form candidate pairs and estimate stereo extrinsics.

Notation. An asynchronous event is a tuple $e_k = (x_k, y_k, t_k, p_k)$ with pixel coordinates $(x_k, y_k)$, microsecond timestamp $t_k$, and polarity $p_k \in \{+1, -1\}$ indicating the direction of the intensity change. Counting events in $1$ ms bins gives the left and right density histograms $g_L(t)$ and $g_R(t)$. Their means over the overlap are $\bar{g}_L, \bar{g}_R$. At lag $\tau$, their NCC is $\rho(\tau)$. We define a right-handed target coordinate system with $Z = 0$. The center in row $i$ and column $j$ has coordinates $X_{ij} = ((j + (i \bmod 2)/2)S, iS, 0)^\top$, where the pitch is $S = 29.0$ mm, $i = 0, \ldots, 3$, and $j = 0, \ldots, 6$, giving $N = 28$ features. We denote the planar homography fitted between ideal object points and detected centers in one monocular window by $H$ and its inlier set by $\mathcal{I}$. The entry at position $(3,3)$ of the target-to-camera rotation matrix is denoted by $R_{22}$ and defines the tilt $\theta = \arccos(\mathrm{clip}(R_{22}))$. We use a pinhole projection with five radial and tangential distortion parameters, $p = \pi(X; K, d)$ [21]. The intrinsic matrix $K$ contains focal lengths $(f_x, f_y)$ and principal point $(c_x, c_y)$, with distortion vector $d = (k_1, k_2, p_1, p_2, k_3)$. Coordinates of the same 3D point in the two camera frames satisfy $X_R = RX_L + T$. The sets of observations passing monocular geometric screening are $\mathcal{O}_L^*$ and $\mathcal{O}_R^*$. Stereo pairs passing cross-projection verification with mean pixel residual $E_{px}$ form the set $\mathcal{C}^\dagger$.

Each pixel independently senses temporal differences in local log intensity $\ell(x, y, t) = \ln I(x, y, t)$. When the accumulated change since the previous event at $t_k - \Delta t_k$ reaches the contrast threshold $C$, the pixel emits an event $e_k$ [1].

$$|\ell(x_k, y_k, t_k) - \ell(x_k, y_k, t_k - \Delta t_k)| \geq C,$$

The polarity $p_k$ is the sign of the log-intensity difference. Under constant illumination, a stationary printed checkerboard or dot target with fixed reflectance satisfies $\partial \ell / \partial t = 0$ and produces no useful events apart from dark-current and hot-pixel noise. Changes can repeatedly exceed $C$ when target edges move across pixels or when the target modulates its own intensity ($\partial \ell / \partial t \neq 0$). We use the latter mechanism by superimposing blinking dots and full-screen white flashes on one display.

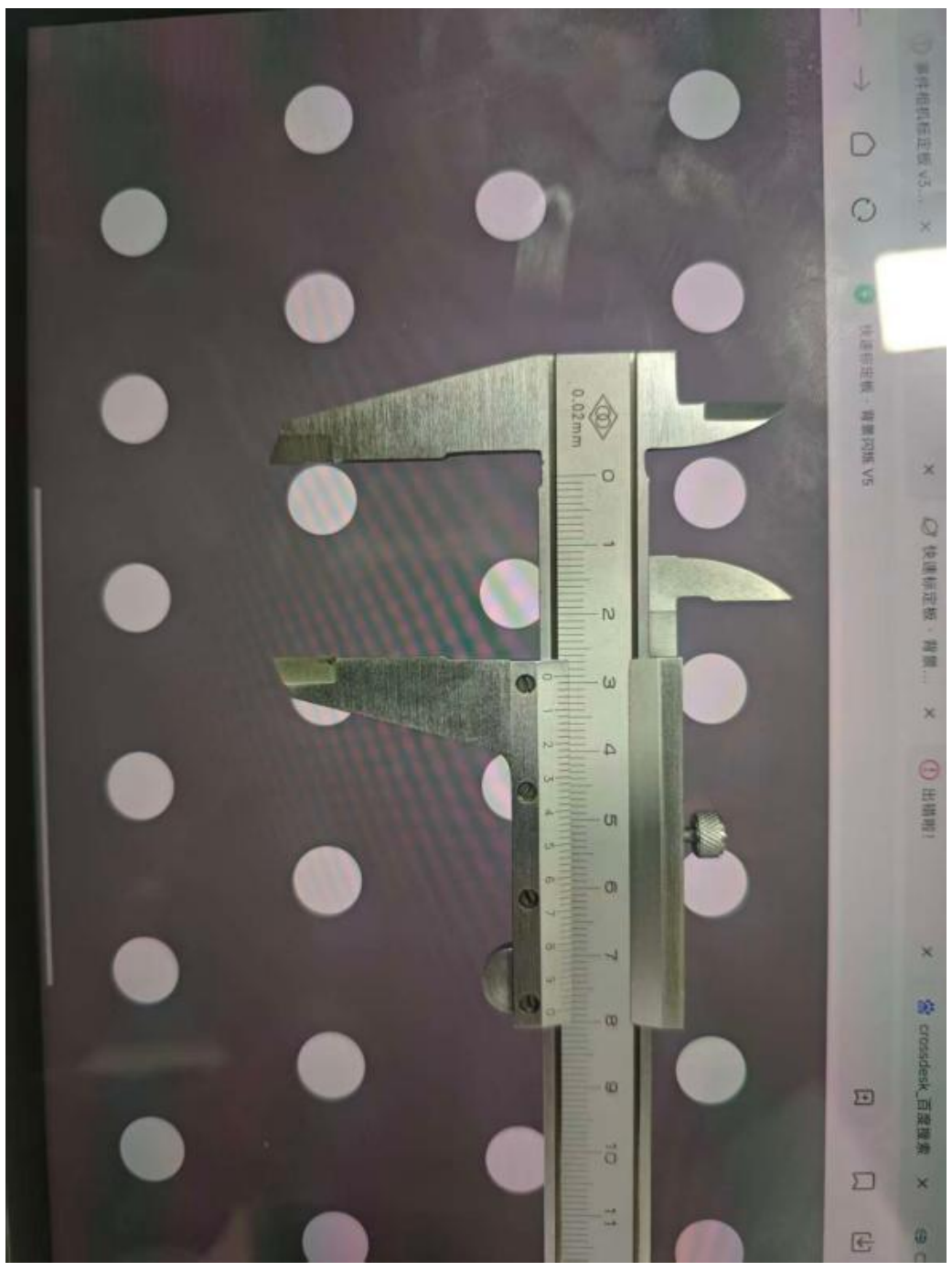

*Fig. 2. Checking the displayed pitch. The caliper jaws align with corresponding edges of adjacent dots in one row. The reading of approximately 29 mm served only to check the display scale. We applied no correction to the calibration parameters.*

The target has four rows of seven solid dots, with adjacent rows staggered by half a pitch. The nominal pitch is $S = 29.0$ mm, the diameter is $0.36S$, and the centers span $6.5S \times 3S$. Fig. 2 shows the pitch check. A $180°$ rotation about the grid center interchanges point $(i, j)$ with $(3-i, 6-j)$, leaving the point set unchanged. A monocular homography test alone cannot resolve this indexing ambiguity. Stereo pairing must also verify point order.

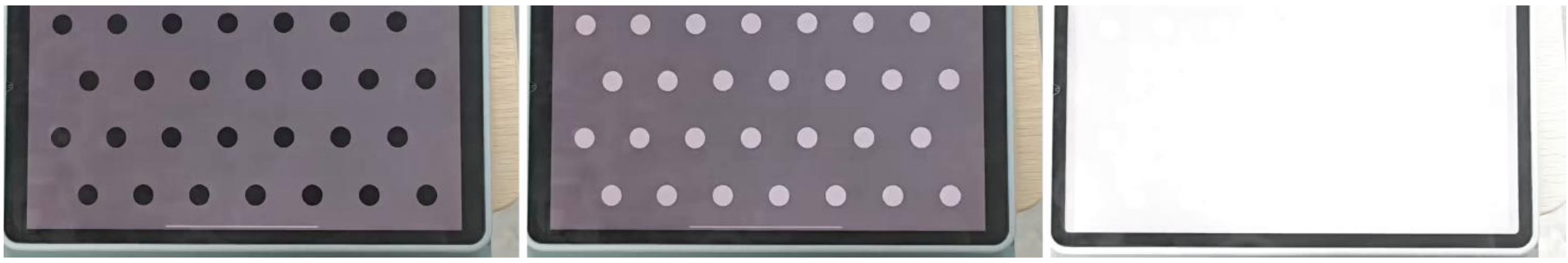

*Fig. 3. Display states from left to right are dark dots, bright dots, and a full-screen white flash. We cropped the browser toolbar from the photographs and brightened the underexposed flash image by approximately 0.5 EV and desaturated it.*

The dots alternate between black and white at 30 Hz on a neutral gray background. Each state nominally lasts 16.7 ms, generating events even during pauses. A translucent white overlay causes a simultaneous surge in both event rates (Fig. 3). The display program sets each flash to 20 ms and waits successively for 200, 400, and 600 ms after the end of each flash. The waits total 1.2 s, giving a nominal cycle of 1.26 s including the three flashes. Display refresh and browser scheduling affect the actual intervals. We estimate the offset directly from events without specifying the actual cycle length. Unequal waits help identify phase within a cycle, although repetition can still produce competing peaks at whole-cycle shifts. Fig. 4 outlines the calibration procedure.

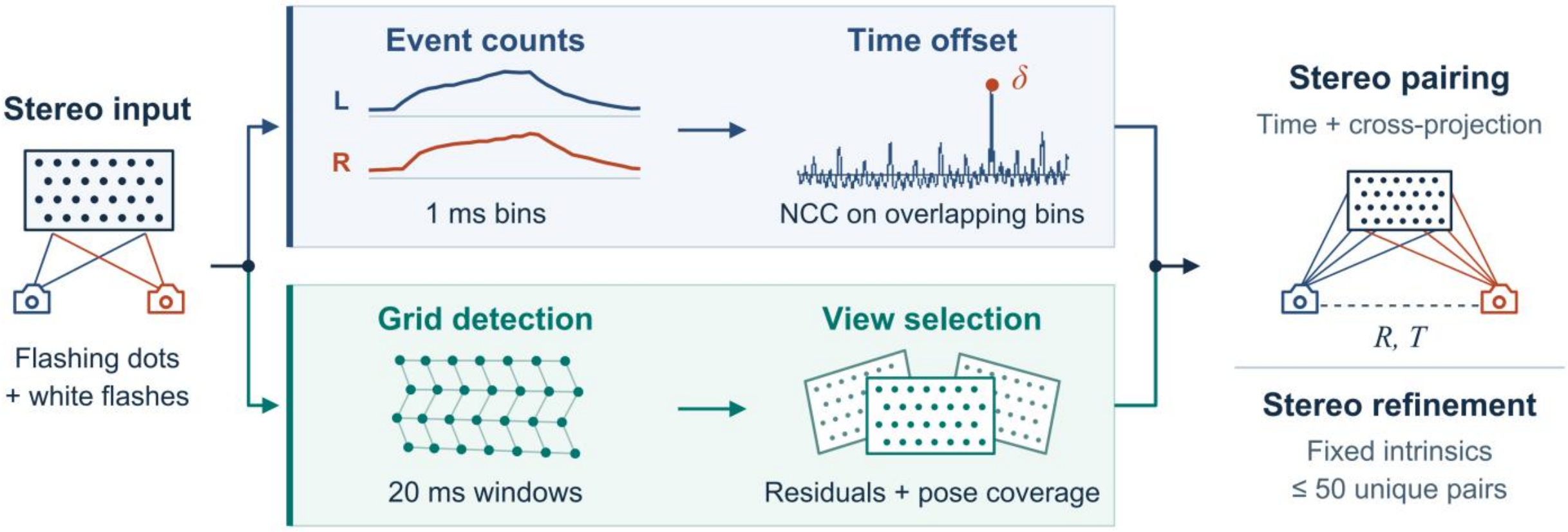

*Fig. 4. Calibration pipeline. Offset estimation and dot detection use the same recording. Stereo pairing uses corrected timestamps and cross-projection errors.*

### *3.2 Resolving Second-Scale Offsets by NCC of 1 ms Event Histograms*

As we read the raw streams, we count all events across each sensor in 1 ms bins to obtain gL and gR before subsampling or flash filtering. We retain flash events for temporal alignment and process them separately for spatial feature extraction (Section 3.3). We allocate 60 s of counts per stream and trim empty bins after the last valid bin.

Aperture settings, viewpoint differences, and partial occlusion can change the relative scale of event counts. To reduce these effects, we measure similarity at lag $\tau$ by normalized cross-correlation (NCC), computing means and variances separately over the valid overlap at each lag.

$$\rho(\tau) = \frac{\sum_t (g_L(t) - \bar{g}_L)(g_R(t+\tau) - \bar{g}_R)}{\sqrt{\sum_t (g_L(t) - \bar{g}_L)^2}\sqrt{\sum_t (g_R(t+\tau) - \bar{g}_R)^2}},$$

We define $\delta = tR - tL$ and correlate left bin t with right bin $t + \tau$ over their overlap. We evaluate 7001 lags from −5000 to +2000 ms in 1 ms steps and select the maximizing $\tau$. Estimation stops if any candidate has less than 1 s of overlap. We subtract the estimated offset from the right timestamps.

Three design choices support estimation over this range.

First, local normalization reduces the dependence of correlation on overlap length. In the raw cross-correlation sum $\sum_t g_L(t)g_R(t+\tau)$, event counts are nonnegative and each unit increase in $|\tau|$ shortens the overlap by one bin, introducing a linear weighting factor $(N - |\tau|)/N$. For equal-length sequences of $N \approx 40000$ ms without padding, this factor at $\tau = +2000$ ms falls to 0.95 and at $\tau = -5000$ ms to 0.875, favoring lags near zero. Normalizing by the local standard deviations at each lag mitigates this attenuation and makes $\rho(\tau)$ invariant to positive rescaling of either event rate.

Second, 1 ms bins resolve the pulse envelope. With a 1 ms step, rounding a continuous peak to the nearest grid point gives a rounding error within $\pm 0.5$ ms. The 200 ms tolerance in Section 3.5 only limits the pairing search. Noise, refresh timing, and drift also affect estimation error. The dots blink at 30 Hz (period 33.3 ms, bright state 16.7 ms). With 20 ms bins, five bins span three cycles, and a bin can straddle a transition. A 50 ms bin exceeds one full period. For a single 20 ms flash, 1 ms bins provide approximately 20 sampling intervals, preserving rate changes around the flash.

Third, we reject alignment if the strongest peak lies within 2 ms of either search boundary or falls below 0.60. We use the peak gap only for the comparison in Section 4.2. Candidate pairs must also satisfy the geometric tests in Section 3.5. Fig. 5 shows a local burst and the full correlation curve at 100 lux.

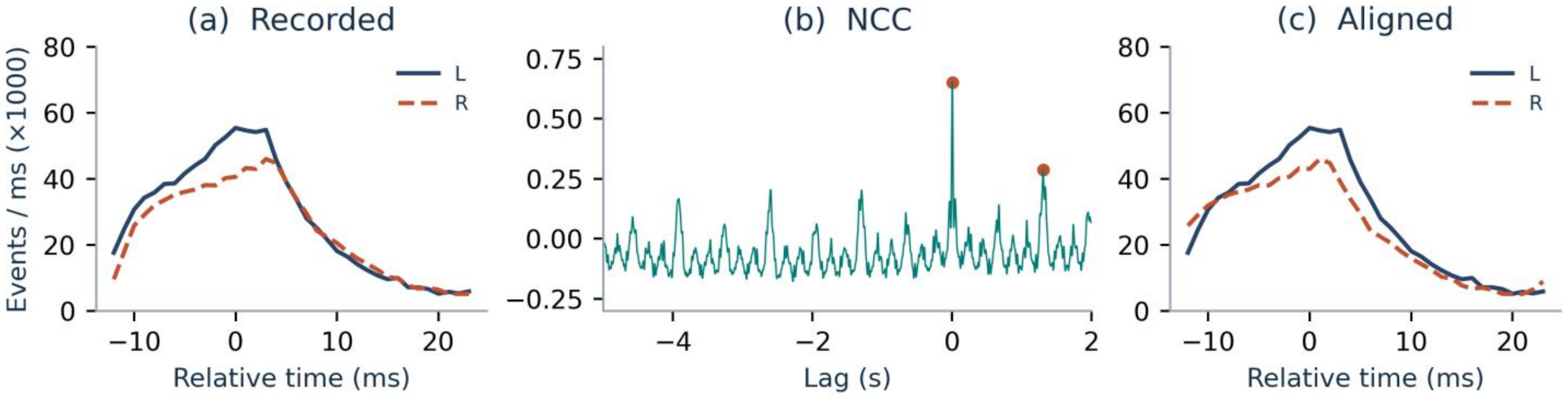

*Fig. 5. Temporal alignment at 100 lux. (a) Stereo event counts on a common local time axis. (b) Full-recording NCC with the dominant and strongest distant peaks marked. (c) Local counts after subtracting 2 ms from the right timestamps.*

### *3.3 Event Density Peak Detection and Monocular Homography Screening*

We extract monocular observations directly from raw events in windows of $\Delta t_{\text{win}} = 20$ ms without reconstructing intensity images. Within each 20 ms window, the 30 Hz dots have a bright phase of 16.7 ms. Each window should therefore contain at least one transition, although detection depends on display refresh and sensor response. We process only windows with at least 50 events. If the count exceeds $N_{\text{max}} = 8 \times 10^4$, we sample $8 \times 10^4$ events uniformly by index. For windows with more than 100 events spanning at least 1 ms, we count events in 1 ms sub-bins starting at the first event. To suppress flash bursts, we discard sub-bins whose counts exceed the mean plus three standard deviations $(\mu + 3\sigma)$. We drop the window if fewer than 50 events remain.

We bin the remaining events on a 4 px spatial grid to obtain a $320 \times 180$ density map for a sensor resolution of $1280 \times 720$. After smoothing with a $5 \times 5$ Gaussian kernel ($\sigma = 1.5$ bin), we set the background threshold to the mean plus $1.2\sigma$ and detect local maxima in neighborhoods of $7 \times 7$ bin (equivalent to $28 \times 28$ px in the image). The 28 px suppression width is smaller than the typical projected dot spacing ($50 \sim 75$ px), reducing the risk of merging neighbors. A dot of diameter $0.36S$ projects onto an area much larger than one 4 px bin. For each connected component of candidate maxima, the peak response must be at least 1.5 times the adaptive threshold and the bounding-box aspect ratio must not exceed $3:1$. This removes elongated responses from the target border. We retain up to 28 coarse peaks in descending order of amplitude.

We refine each peak to subpixel precision using the retained event coordinates. A 2D k-d tree gives the median nearest-neighbor distance among peaks as an estimate of local grid spacing $\hat{s}_{px}$. In a square of half-width $0.216\,\hat{s}_{px}$ around each peak, we average the coordinates of positive events ($p_k > 0$, or ON events) from dark-to-bright transitions. With fewer than five ON events we use the centroid of all events. With fewer than three events in total we keep the coarse peak. Principal component analysis (PCA) estimates the direction perpendicular to the rows for an initial four-way split. For complete grids, we iteratively refine row assignments by homographic reprojection and sort points along each row. We require a $4 \times 7$ grid of 28 image points $p_{ij}$.

To reject spurious grids, we verify the ordered points using planar homography RANSAC [22]. Given ideal planar points $X_{ij} = ((j + (i \bmod 2)/2)S, iS, 0)^\top$ and detected image points satisfying $p_{ij} \sim HX_{ij}$, the $28$ point correspondences constrain a model with $8$ degrees of freedom represented by $H$ with an overdetermination factor of $7$. We use a reprojection threshold of $\epsilon_H = 5.0$ px (at $1280 \times 720$ and $f_x \approx 1640$ px, the angular equivalent is $5/1640 = 3.0 \times 10^{-3}$ rad $\approx 0.17^\circ$) and accept a window only if $|\mathcal{I}| \geq 26/28$. Requiring at least $26$ points to agree with one planar projection reduces false detections based on peak count alone. We timestamp each window at its midpoint and denote the accepted sets by $\mathcal{O}_L^*$ and $\mathcal{O}_R^*$. Incorrect orderings can still satisfy this test, so we subsequently verify stereo projection consistency.

### *3.4 Monocular View Selection and Constraint Checks Within One Recording*

The accepted sets $\mathcal{O}_L^*$ and $\mathcal{O}_R^*$ contain 28-point grids that pass the homography test. Pose diversity affects how reliably the data constrain intrinsics. A pause can produce many nearly fronto-parallel views ($\theta \approx 0^\circ$). Consider the limiting case $\theta = 0^\circ$ with parallel target and camera axes and zero lateral translation. All $28$ dots lie at the same depth $Z_0$. For horizontal object coordinate $(j + (i \bmod 2)/2)S$, the undistorted projection reduces to $u_{ij} = f_x(j + (i \bmod 2)/2)S/Z_0 + c_x$. For any scale factor $\lambda > 0$, replacing focal length and depth by $(\lambda f_x, \lambda Z_0)$ reproduces the horizontal coordinates of all $28$ points exactly. Scaling the vertical focal length likewise preserves vertical coordinates. The monocular objective is therefore constant along $f_x/Z_0 = \text{const}$. When nearly fronto-parallel views dominate, focal length estimates become sensitive to sample selection.

A tilt of $\theta > 0^\circ$ breaks this coupling to first order. The target spans $L = 6S = 174.0$ mm along a row. For rotation about the vertical target axis through angle $\theta$, the depth difference between the ends is $\Delta Z = L\sin\theta$. The relative perspective term governing the separability of focal length $f_x$ and depth $Z$ is

$$\varepsilon = \frac{\Delta Z}{Z} = \frac{N_{px}\sin\theta}{f_x},$$

where $N_{px}$ is the horizontal pixel span of a fronto-parallel target at the same center depth. In our setup ($f_x \approx 1640$ px), a $174$ mm span projects to approximately $N_{px} = 402$ px at typical working distances, with a dot spacing of about $68$ px. A nearly frontal view ($\theta = 3^\circ$) gives only $\varepsilon = 1.3\%$. At $\theta = 10^\circ$, the relative depth difference $\varepsilon$ rises to $4.3\%$. The ratio $\sin 10^\circ/\sin 3^\circ \approx 3.3$ is independent of focal length $f_x$ and viewing distance. We therefore prioritize views with $\theta \geq \theta_{\min} = 10^\circ$ for final selection. Constraint strength also depends on tilt direction, distance, and grid coverage.

During pauses, several adjacent windows may satisfy the tilt criterion. To limit repeated poses, we select observations by residual and diversity before both initialization and final estimation. Let $e_i$ denote the mean pixel residual in window i, m its median across windows, and MAD the median of $|e_i - m|$. We retain windows with $e_i \leq \text{clip}(m + 3.5 \times 1.4826 \times \text{MAD}, 0.65, 2.0)$. The lower bound in pixels prevents excessive rejection and the upper bound limits large residuals.

When the candidate count exceeds the cap, we assign $q_i = 1/[1 + (e_i / \max(m', 0.35))^2]$, where $m'$ is the current median residual. We first select the window with the highest $q_i$. At each subsequent step, we maximize the product of $q_i$ and the squared minimum feature distance to the selected set. Only the nearest distance for each remaining candidate needs updating.

For initialization, we compute homography residuals, discard windows with a maximum point residual above 6 px, and prioritize those with a maximum of at most 3 px. The selection features comprise the first two entries of the last homography row scaled by 6S, the grid center, and the projected scale. Scale is the square root of the sum of the horizontal and vertical coordinate variances. We divide both center and scale by image width. We use up to 24 windows to initialize intrinsics and distortion with a fixed focal length ratio and zero tangential distortion.

We then estimate each target pose using the initial parameters. We reject windows with nonpositive target-origin depth, maximum point residual above 6 px, or mean residual above 2 px. The unit target normal replaces the perspective gradient, while center and scale remain. We prioritize views with tilt of at least 10° and mean perspective-n-point (PnP) residual below 1 px. We use up to 40 windows to reestimate intrinsics and five distortion coefficients, releasing the focal length ratio and tangential distortion constraints.

To check for independent constraints, we subtract (640, 360) px from the image coordinates, divide by 1680 px, and refit each homography H. This normalization only standardizes coordinate scales. For the first two columns $h_1$ and $h_2$ of H, orthogonality and equal length give $h_1^T B h_2 = 0$ and $h_1^T B h_1 - h_2^T B h_2 = 0$, where $K'$ is the intrinsic matrix in normalized coordinates and $B = (K'^{-1})^T K'^{-1}$. We treat the six independent entries of B as unknowns and normalize each coefficient row to unit Euclidean norm. The resulting $2n \times 6$ constraint matrix for n windows has singular values $\sigma_1 \geq \ldots \geq \sigma_6$.

Both stages first sample the preferred set and require at least four windows per set. We use $\sigma_5/\sigma_1$ to measure the relative strength of the first five constraint directions and $\sigma_6/\sigma_5$ to assess separation of the smallest singular direction. We accept the set immediately if $\sigma_5/\sigma_1 \geq 0.01$, $\sigma_6/\sigma_5 \leq 0.50$, and at least 12 windows are available. Otherwise, if additional observations pass the residual tests, we repeat selection over the full eligible set.

We reject sets with $\sigma_5/\sigma_1 < 0.001$ or $\sigma_6/\sigma_5 \geq 0.90$. We rank the remaining sets first by whether both ratio tests pass, then by window count capped at 12, and finally by $(\sigma_5/\sigma_1)(1 - \sigma_6/\sigma_5)$. We flag a solution as weakly constrained if its set fails either ratio test. Estimation stops if no usable set remains. The thresholds are empirical. Expanding the pool reuses observations without increasing the number of full intrinsic calibrations.

### *3.5 Stereo Association, Cross-Projection Screening, and Fixed-Intrinsic Refinement*

Monocular selection limits only the windows used to estimate intrinsics. Stereo association reuses all windows passing the homography test in each view. With $\delta = tR - tL$, we find the right window closest to $tL + \delta$ for each left window and retain pairs satisfying $|tR - tL - \delta| < 200$ ms. This wide search accommodates consecutive missed grids in either view but can assign several left windows to one right window.

Temporal proximity alone does not guarantee pose consistency. Motion between observations can produce different poses even after clock correction. Consider rotation about the optical axis. A half-span of $r = 87$ mm gives an image radius of approximately $N_{px}r/L = 201$ px. A small rotation $\alpha$ between samples displaces an edge point by about $201 \cdot \alpha$ pixels for angles in radians. At $\alpha = 1^\circ$, the displacement reaches 3.5 px, about 1.2 times the screening threshold below. The equivalent angle at the edge is approximately $\alpha_{\min} = 0.86^\circ$. Because the actual criterion averages residuals over all dots, this angle does not represent a minimum detectable mismatch.

With intrinsics fixed, we solve PnP once for each participating window and cache the pose. We discard pairs if either pose fails and stop if fewer than four distinct right windows remain. We shuffle candidates with seed 11 and sample up to 300 pairs without replacement to generate extrinsic hypotheses. Given target poses $(R^L, t^L)$ and $(R^R, t^R)$, the hypothesized stereo rotation is $R_{st} = R^R(R^L)^T$ and the translation is $t_{st} = t^R - R_{st}t^L$. We project the 3D target points recovered in the left view into the right view in batches and compute the mean cross-projection error for each pair.

$$E_{px} = \frac{1}{N}\sum_{k=1}^{N} \|\pi_R \quad \left(R_{st}P_L^{(k)} + T_{st}\right) - p_R^{(k)}\|_2, \qquad N = 28.$$

We retain candidates only if all projected points have positive depth and the mean error is below 3 px. Each right window contributes only the pair with the lowest cross-projection error, breaking ties by smaller time difference. We maximize support from distinct right windows and break ties by lower median inlier residual. We stop if no hypothesis receives at least four votes. The support fraction uses the number of distinct right windows after temporal association and before removing PnP failures as its denominator. We reject stereo calibration if the winning fraction is below 50%.

We reapply the median and MAD rule of Section 3.4 to the winning inliers, clipping the threshold to 1–3 px. If fewer than four pairs survive, we revert to the deduplicated inliers passing the 3 px test. We stop if fewer than four remain. For more than 50 pairs, we use the left target normal and normalized grid centers in both views as features, weight by cross-projection error, and select 50 pairs using Section 3.4.

Finally, we minimize stereo reprojection error over the selected pairs with both cameras’ intrinsics and distortion fixed. The relative rotation and translation contribute six shared degrees of freedom. Each pair also has its own unknown target pose.

### *3.6 Streaming Implementation and Computational Complexity*

We scan each RAW stream once, accumulating histograms and extracting grids concurrently. Offset estimation uses all binned counts. Monocular selection and stereo pairing reuse the extracted observations. For sequences of length approximately $M$, we compute linear cross-correlation by zero-padded FFT and overlap statistics by prefix sums in $O(M \log M)$ time. Exhaustive nearest-neighbor search over $nL$ and $nR$ accepted windows costs $O(nL\ nR)$. Quality-weighted selection of $k$ windows from $n$ candidates takes $O(nk)$ distance updates and $O(n)$ extra storage. Each of at most 300 extrinsic hypotheses requires batch projection and sorting. Initialization, final monocular calibration, and stereo refinement use at most 24 views, 40 views, and 50 pairs, respectively.

## IV. EXPERIMENTS

The composite target continues to generate events during pauses. We first test whether the streams distinguish candidate offsets separated by multiple blinking periods. We then examine the geometric constraints retained after automatic selection, since consecutive observations during pauses often have similar poses. Finally, we evaluate reconstruction scale using a separate two-dot target excluded from calibration.

### *4.1 Experimental Setup and Evaluation Protocol*

We mounted two $1280 \times 720$ event cameras with 8 mm lenses on an aluminum rail and connected each separately to the host. A single acquisition command started the cameras sequentially without a synchronization cable or external trigger (Fig. 6). The 29.0 mm grid pitch of the target in Section 3.1 was the only scale input to calibration.

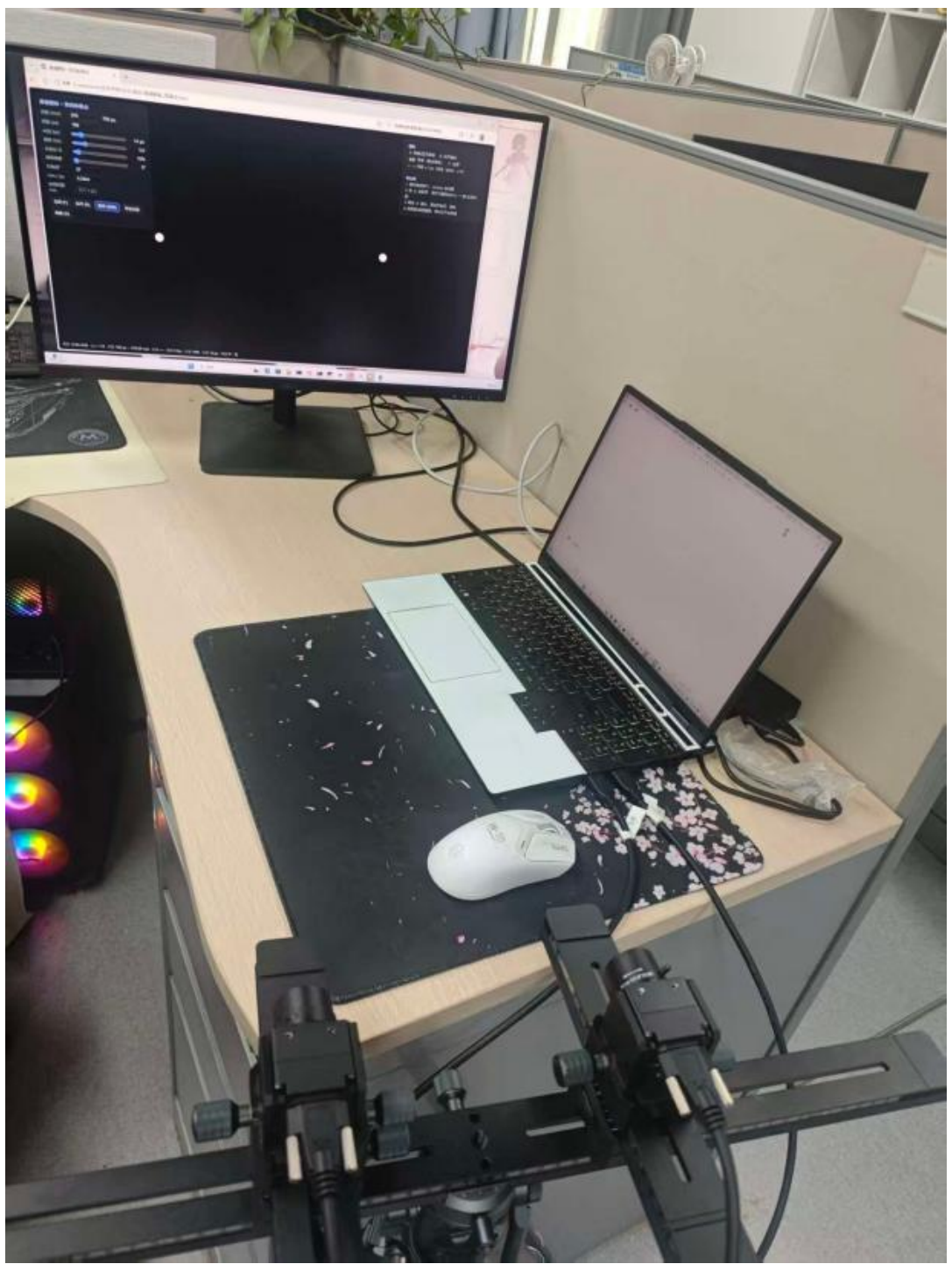

*Fig. 6. Stereo setup. Both cameras share a rail and connect separately to the host. The upper-left monitor displays the independent two-dot target with a center spacing of 275.56 mm.*

With the original mount, we acquired one continuous recording each in a dark room at 10 lux, indoors at 100 lux, and outdoors at 3000 lux. The operator varied target position and tilt within the shared field of view without a prescribed trajectory or manual frame selection. In that order, left/right durations were 39.184/39.188, 36.364/36.364, and 31.236/31.237 s. Dividing each stream into 20 ms windows yielded 1960, 1819, and 1563 windows per camera, respectively. Mean left/right event rates were 8.06/9.11, 8.44/9.95, and 8.59/10.05 million events/s (Fig. 7).

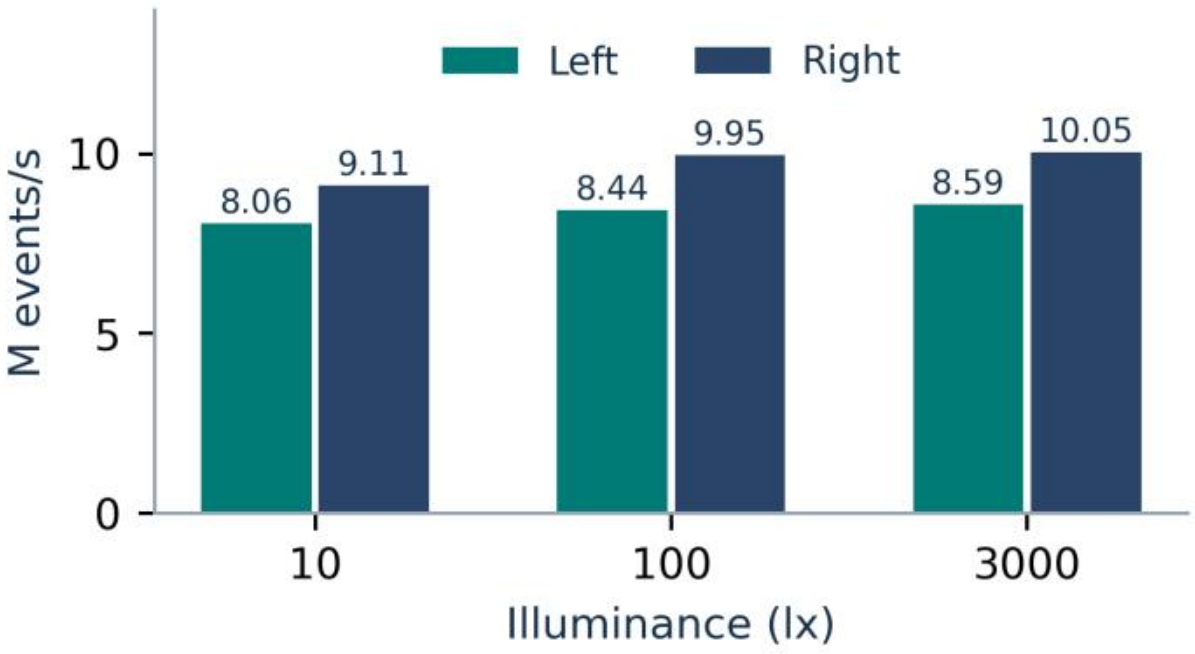

*Fig. 7. Mean left and right event rates in the three continuous recordings.*

We recorded separate two-dot sequences at 10 and 100 lux on the original mount solely for distance validation. To isolate the effect of flash spacing, we changed the stereo mount and recorded three excitation patterns with the same cameras, lenses, and display. We used these recordings only for timing analysis and excluded them from geometric calibration of the original rig. All temporal subdivisions, offset injections, and repeated calibrations reused existing recordings.

### *4.2 Composite Strobing and Clock Offset Estimation*

When several cycles produce peaks of similar height, the dominant peak alone provides little evidence of uniqueness. We define the peak gap $\Delta\rho$ as the dominant NCC peak minus the strongest competing peak more than 100 ms away. A larger gap indicates better separation from distant candidates. Offset estimation still uses the height and boundary tests in Section 3.2.

All three patterns used dots blinking at 30 Hz. Pattern A displayed dots alone. Patterns B and C added nominally 20 ms full-screen white flashes. After each flash, B waited 400 ms and C cycled through 200, 400, and 600 ms, giving the same mean programmed wait. We defined positive lag as the second acquisition channel’s timestamp minus the first’s. For each pattern, the first 60 s comprised three consecutive 20 s segments of stationary, intermittent, and continuous motion. We computed overlap-normalized NCC over [−5 s, +2 s] in 1 ms bins for the full interval and each segment.

To check the actual timing, we clustered bins exceeding 9000 events per millisecond in each stream. A gap greater than 100 ms between successive above-threshold bins started a new cluster. The first bin marked burst onset. This check did not enter offset estimation. We detected no such bursts for A. Both channels recorded 141 bursts each for B and 140 each for C. The median interval between onsets was 425 ms for B. For C, the medians by cycle position were 225, 425, and 625 ms. The median time from each onset to the third subsequent onset was 1283 ms.

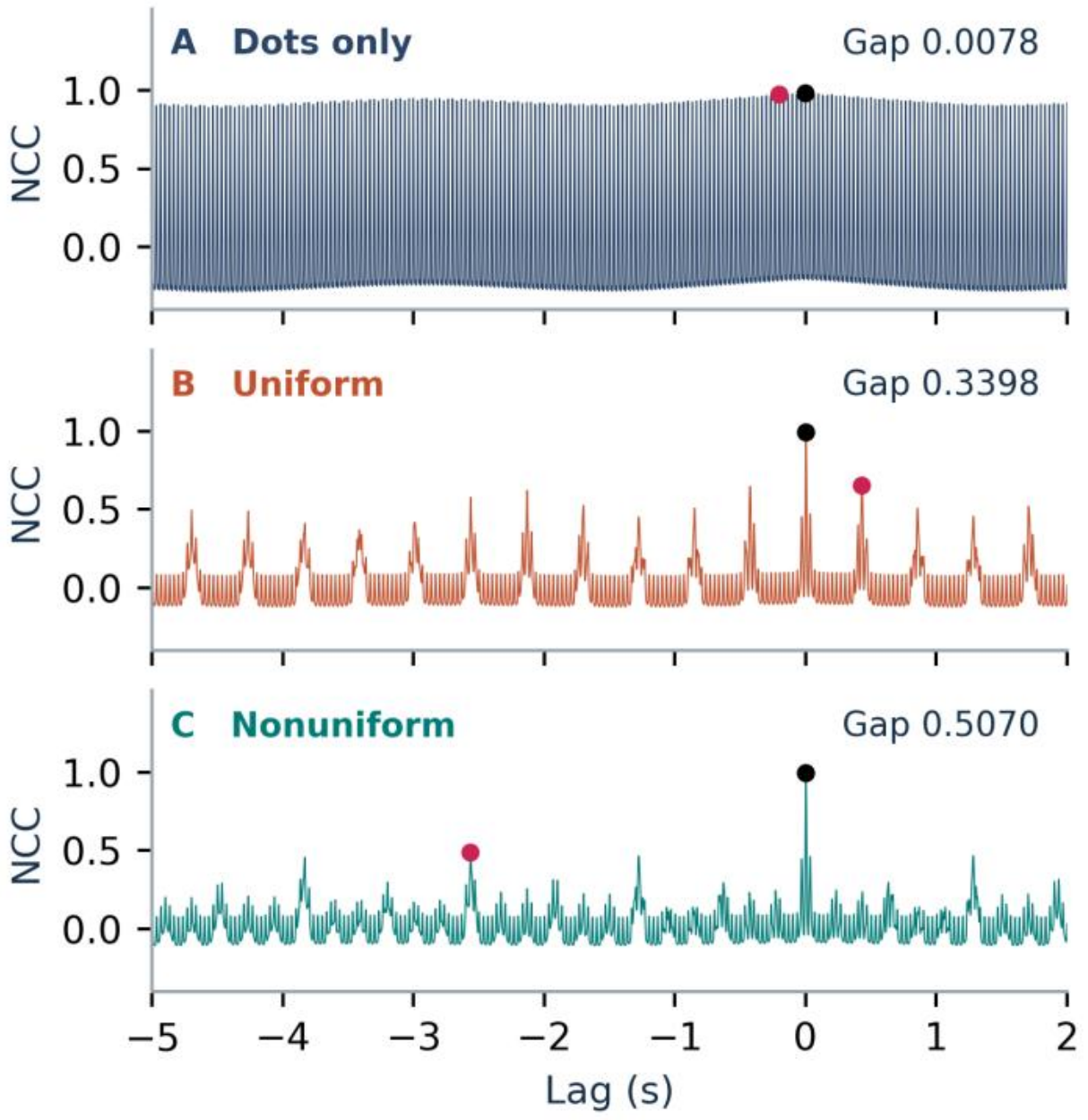

*Fig. 8. NCC curves over 60 s for each pattern. Dark markers indicate dominant peaks and red markers indicate the strongest competitors outside ±100 ms of each dominant peak.*

*TABLE II. Peak gap $\Delta\rho$ by excitation pattern and motion condition*

| Interval | **A** | **B** | **C** |
| --- | --- | --- | --- |
| Stationary | <0.0001 | 0.3136 | 0.4624 |
| Intermittent motion | 0.0120 | 0.2557 | 0.4962 |
| Continuous motion | 0.0076 | 0.3560 | 0.4575 |
| Full recording | **0.0078** | **0.3398** | **0.5070** |

All three full-recording peaks exceeded 0.98 (Fig. 8), yet $\Delta\rho$ was only 0.0078 for dots alone. In the stationary segment of A, correlations at −1533 and −2233 ms were both approximately 0.9886 and differed by less than 0.0001. The dominant lag differed from the 0 ms lag in both subsequent segments. Uniform flashes increased the full-recording gap to 0.3398.

Switching from uniform to nonuniform spacing changed the dominant peak only from 0.9925 to 0.9935 but reduced the strongest competing peak from 0.6528 to 0.4865. The full-recording gap thus rose to 0.5070. All three motion segments followed the order C > B > A (Table II). Even with a stationary target, C achieved a gap of 0.4624. Changing the exclusion half-width to 50 or 200 ms preserved the full-recording ranking.

All three segments peaked at +4 ms for B and +3 ms for C. Different clock origins preclude ranking patterns by peak location. With one recording per pattern, these segment results describe peak separation only in the recorded trials.

On the original mount, the calibration recordings at 10, 100, and 3000 lux peaked at +6, +2, and +4 ms with NCC values of 0.7313, 0.6521, and 0.7141, respectively. The strongest distant competitors at −2594, +1304, and +1309 ms lay approximately two, one, and one flash cycles away. The corresponding gaps were 0.3931, 0.3651, and 0.4182.

All three observed startup offsets were on the millisecond scale. To test recovery of second-scale offsets, we shifted only the right time origin in the 100 lux recording, preserving event content and spatial observations within each window. Injecting +1779 and −1779 ms yielded estimates of +1781 and −1777 ms. Relative to the original +2 ms peak, the estimated changes differed from the injected shifts by 0 ms in both cases. The peak remained at 0.6521 and the final pair selections were identical.

After shifts of +3600 and −5500 ms, the maximum correlations within the search range fell to 0.3372 and 0.3318, both below the acceptance threshold. Extending the range to ±6500 ms recovered peaks at +3602 and −5498 ms. Two additional shifts placed the expected peaks exactly at +2000 and −5000 ms. Both triggered boundary rejection.

We compared peaks before rejection across the three recordings using the same bins and search range. Raw cross-correlation of event counts gave the same lags as count-based NCC. Setting bins above 9000 events per millisecond to one and all others to zero gave binary NCC peaks at +5, +1, and +3 ms. The gaps fell to 0.265, 0.210, and 0.299. Binary peaks ranged from 0.399 to 0.463, so applying the count-based threshold of 0.60 would reject all three recordings.

After shifting each right time axis by ±1779 ms, all three correlation methods recovered the increments with 0 ms error relative to their own original peaks. Preserving count amplitudes helped distinguish competing peaks in these data. Normalization did not change the count-based peak locations. Because shifting timestamps preserves the overlapping samples at alignment, absolute synchronization error still requires an independent time reference.

### *4.3 Observation Yield and Geometric Screening*

Adjacent windows can repeatedly capture the same pose during pauses. To distinguish observation yield from geometric information, we compare complete-grid counts for two center detectors, examine the pose distribution used for monocular calibration, and quantify reuse of right windows in stereo pairing.

We applied both detectors to each RAW recording. The accumulated-frame method (B) counts events in 2 × 2 pixel bins over 20 ms, applies Gaussian smoothing ($\sigma = 1.5$ bins) and per-window linear normalization, and detects bright blobs with OpenCV SimpleBlobDetector. Thresholds start at 20 and increase by 15 while below 245. Blob areas must lie in [6, 1200) $bins^2$, with at least two detections across thresholds. The density-peak method (D) follows Section 3.3.

Both methods share event sampling, flash filtering, grid ordering, homography screening, and offset estimation. Across both cameras, 3920, 3638, and 3126 windows met the 50-event minimum in the three recordings. Of these, 6.99%, 3.74%, and 4.61% yielded accepted complete grids with B, compared with 27.47%, 24.99%, and 26.14% with D. These percentages measure usable observation yield. Estimating recall would require per-window visibility labels.

From density-peak detections, we selected 24 windows per camera for initialization and 40 for final intrinsic calibration. Using the final intrinsics, we recovered each target rotation and took its third column as the unit normal (Fig. 9). Maximum pairwise angles between normals were 73.5°, 76.8°, and 72.8° on the left and 73.1°, 82.9°, and 80.4° on the right. The convex hulls of the selected centers covered 61.1%–77.1% of the image area.

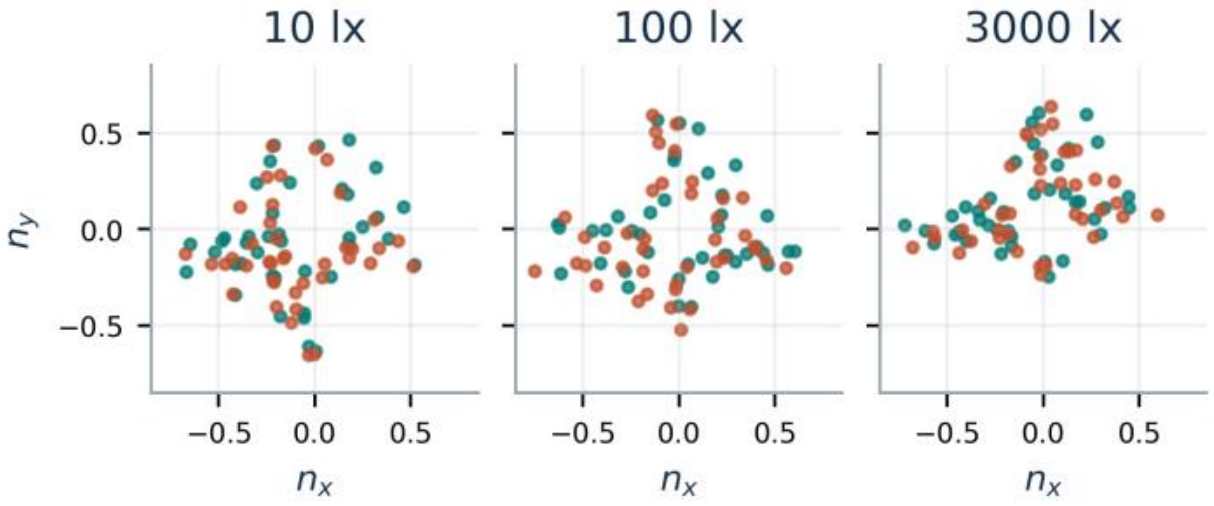

*Fig. 9. First two components of the selected target normals in each recording. Teal denotes the left camera and orange the right.*

The 40 final windows in each set yielded an 80 × 6 constraint matrix (Section 3.4). Across six sets, $\sigma_5/\sigma_1$ ranged from 0.126 to 0.170 and $\sigma_6/\sigma_5$ from 0.059 to 0.090, rounded to three decimals. Repeating one left observation at 100 lux 40 times produced a matrix of rank at most two, and the algorithm rejected the set. Adding other measured poses to the candidate pool allowed the expanded set to pass. This constructed case tests selection logic and does not establish identifiability of the full nonlinear model.

After intrinsic calibration, we paired all windows passing the homography test. A 200 ms search tolerance yielded 313, 227, and 249 candidate pairs involving 246, 203, and 209 distinct right windows. With one vote per right window, cross-projection screening yielded 214, 185, and 185 votes, corresponding to support fractions of 87.0%, 91.1%, and 88.5%.

None of the 50 final pairs per recording reused a right window. After offset correction, median absolute time differences were 6, 2, and 4 ms and maxima were 14, 2, and 16 ms, well below the search tolerance. Holding intrinsics and offsets fixed, we varied the tolerance, regenerated extrinsic hypotheses, and repeated stereo selection and optimization (Table III).

*TABLE III. Stereo RMS error (px) versus association tolerance and voting rule. The last row allows repeated votes per right window.*

| Tolerance (ms) | **10 lux** | **100 lux** | **3000 lux** |
|---|---|---|---|
| 10 | 0.799 | 0.593 | 0.774 |
| 20 | 0.836 | 0.593 | 0.731 |
| 50 | 0.840 | 0.593 | 0.731 |
| 100 | 0.840 | 0.593 | 0.731 |
| 200 | 0.840 | 0.593 | 0.731 |
| 300 | 0.840 | 0.593 | 0.731 |
| 500 | 0.840 | 0.593 | 0.731 |
| 200, multiple votes | 0.840 | 0.635 | 0.715 |

Stereo RMS remained unchanged within each recording at tolerances of 50, 100, 200, 300, and 500 ms. At 10 ms, RMS fell to 0.799 px at 10 lux and rose to 0.774 px at 3000 lux. Allowing repeated votes gave RMS values of 0.840, 0.635, and 0.715 px. Limiting votes controlled the weight of repeated observations but did not consistently reduce fitting error.

At 10 lux, mean reconstructed spacings on the independent target were 273.96 and 273.58 mm at tolerances of 20 and 200 ms, respectively. At 100 lux, all settings gave 274.29 mm. A 200 ms search tolerance was adequate for these data. Its suitability at other motion speeds remains to be evaluated.

### *4.4 Calibration Results and Effects of Observation Selection*

All three recordings yielded intrinsic and extrinsic estimates without weak-constraint flags. Root-mean-square (RMS) reprojection errors ranged from 0.320 to 0.475 px for monocular calibration and from 0.593 to 0.840 px for stereo calibration. Table IV reports parameters, observation counts, and runtimes.

The estimated baselines were 155.01, 153.81, and 153.97 mm, spanning approximately 1.21 mm or 0.78% of the smallest estimate. Horizontal focal lengths ranged from 1612.27 to 1619.32 px on the left and from 1616.35 to 1637.01 px on the right. Recording duration, pose distribution, and illuminance varied together, so the differences cannot be attributed to illuminance alone.

To evaluate the full screening procedure, we compared it with a baseline initialized at a fixed focal length of 1680 px and zero distortion. The baseline randomly selected 40 monocular windows with tilt of at least 10° and mean PnP residual below 1 px. It chose extrinsics by cross-projection inlier count and randomly selected 50 pairs without restricting right-window reuse. Monocular and stereo sampling used seeds 42 and 11, respectively. Stereo RMS values were 1.151, 1.121, and 1.328 px. This comparison changes initialization, selection, and pairing together.

TABLE IV. Calibration results at three illuminance levels. Both support counts and denominators count distinct right windows. Runtime is serial wall-clock time from reading both RAW streams through stereo calibration.

| Quantity | **10 lux** | **100 lux** | **3000 lux** |
|---|---|---|---|
| $f_x, f_y$ (left, px) | 1619.32, 1620.39 | 1615.03, 1614.93 | 1612.27, 1610.51 |
| $c_x, c_y$ (left, px) | 658.35, 362.01 | 656.55, 370.03 | 637.52, 347.66 |
| $k_1, k_2, p_1, p_2, k_3$ (left) | -0.1327, 0.3575,<br>0.00057, -0.00138, -0.7553 | -0.0973, -0.1050,<br>0.00051, -0.00152, 0.9967 | -0.1252, 0.6365,<br>-0.00253, -0.00439, -3.1173 |
| $f_x, f_y$ (right, px) | 1621.71, 1622.09 | 1616.35, 1617.18 | 1637.01, 1635.57 |
| $c_x, c_y$ (right, px) | 684.26, 401.45 | 673.82, 413.12 | 681.05, 398.60 |
| $k_1, k_2, p_1, p_2, k_3$ (right) | -0.0978, 0.0264,<br>-0.00066, -0.00048, 0.4492 | -0.1032, 0.0376,<br>-0.00010, -0.00205, 0.4862 | -0.1391, 0.4834,<br>-0.00162, -0.00105, -1.3867 |
| Monocular RMS (L/R, px) | 0.376 / 0.320 | 0.395 / 0.419 | 0.475 / 0.351 |
| Stereo RMS (px) | 0.840 | 0.593 | 0.731 |
| Homography passes (L/R) | 528 / 549 | 452 / 457 | 409 / 408 |
| Preferred views (L/R) | 320 / 396 | 264 / 264 | 206 / 239 |
| Votes / distinct right windows | 214 / 246 | 185 / 203 | 185 / 209 |
| Stereo pairs | 50 | 50 | 50 |
| Baseline (mm) | 155.01 | 153.81 | 153.97 |
| $\delta$ (ms) | +6 | +2 | +4 |
| $\rho$ at $\delta$ | 0.7313 | 0.6521 | 0.7141 |
| Total runtime (s) | 190.06 | 182.42 | 158.15 |

To isolate the two selection stages, we replaced one at a time with random sampling (Fig. 10). Randomizing only final monocular selection gave stereo RMS values of 0.917, 0.601, and 0.770 px. Randomizing only stereo inlier selection gave 1.016, 1.011, and 1.116 px. Removing only the MAD cutoff in final monocular selection while retaining the absolute residual limits left all three selections unchanged.

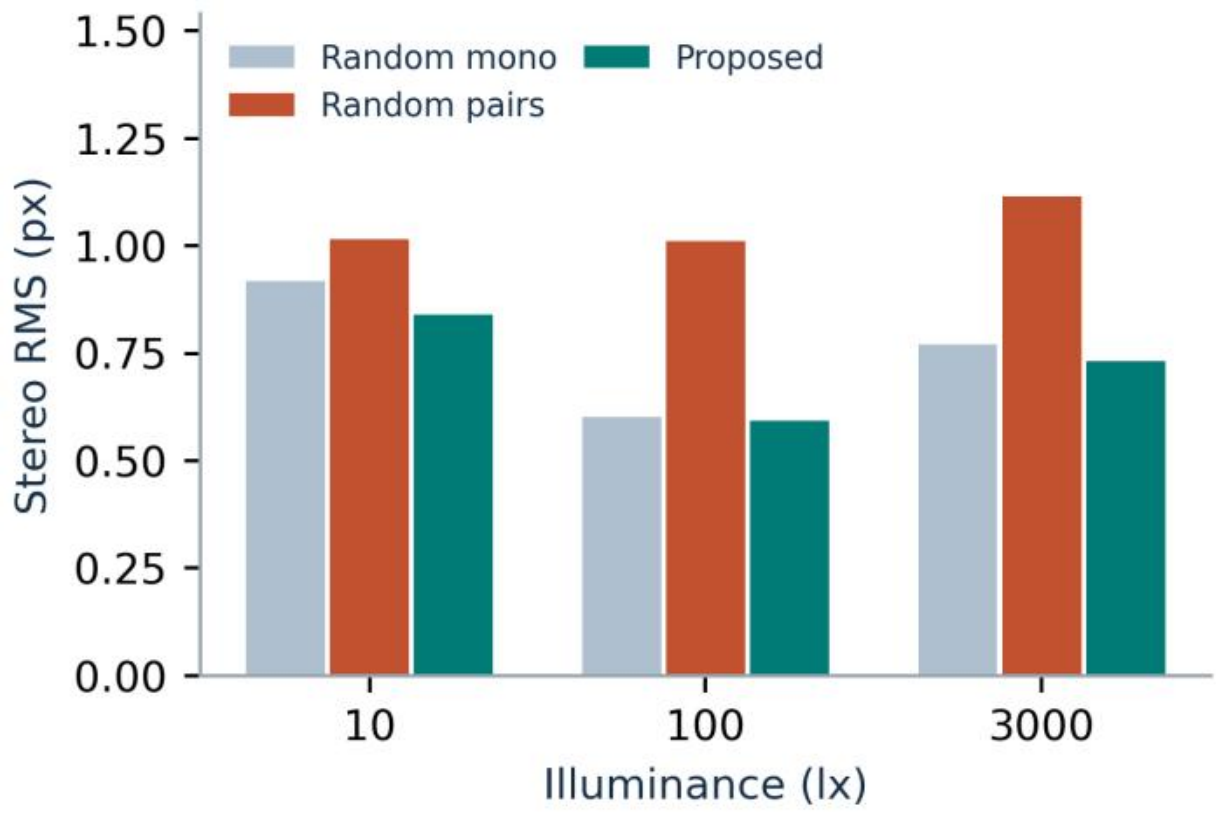

*Fig. 10. Stereo RMS when random sampling replaces either final monocular selection or stereo pair selection.*

These RMS values describe observations selected by each procedure. To evaluate unseen poses, we held out the last second of every 5 s block and trained on the interval from 0.2 to 3.8 s within each block. We reestimated only the target pose in held-out windows. Across six camera–recording combinations, the median per-window mean reprojection error ranged from 0.498 to 0.710 px. Relative to random final monocular selection, errors decreased in three cases and increased in three, with all differences below 0.024 px. Better fits on selected samples did not consistently transfer to held-out windows.

We ran OpenCV 4.10.0 with one thread on the same Windows host. Serial runtimes from reading both RAW streams through stereo calibration were 190.06, 182.42, and 158.15 s, excluding plotting. Reading and detection accounted for 93.3%, 92.9%, and 91.6%, respectively. Capping observation counts bounded the geometric optimization problem, but front-end processing still dominated runtime.

### *4.5 Independent Distance Validation and Method Comparisons*

We evaluated metric reconstruction using an independent two-dot target with a center spacing of 275.56 mm. This reference length was used solely for evaluation and played no role in calibration, selection, or triangulation. We divided the two-dot sequences at 10 and 100 lux into 20 ms windows and recovered distances by epipolar matching and triangulation. We acquired no independent validation sequence at 3000 lux.

The two recordings yielded 182/184 and 243/245 valid windows, respectively (Fig. 11). Mean distances fell below the reference by 1.976 and 1.266 mm, with maximum absolute per-window deviations of 4.128 and 3.611 mm. In Table V, mean bias measures scale error and standard deviation describes within-recording variation.

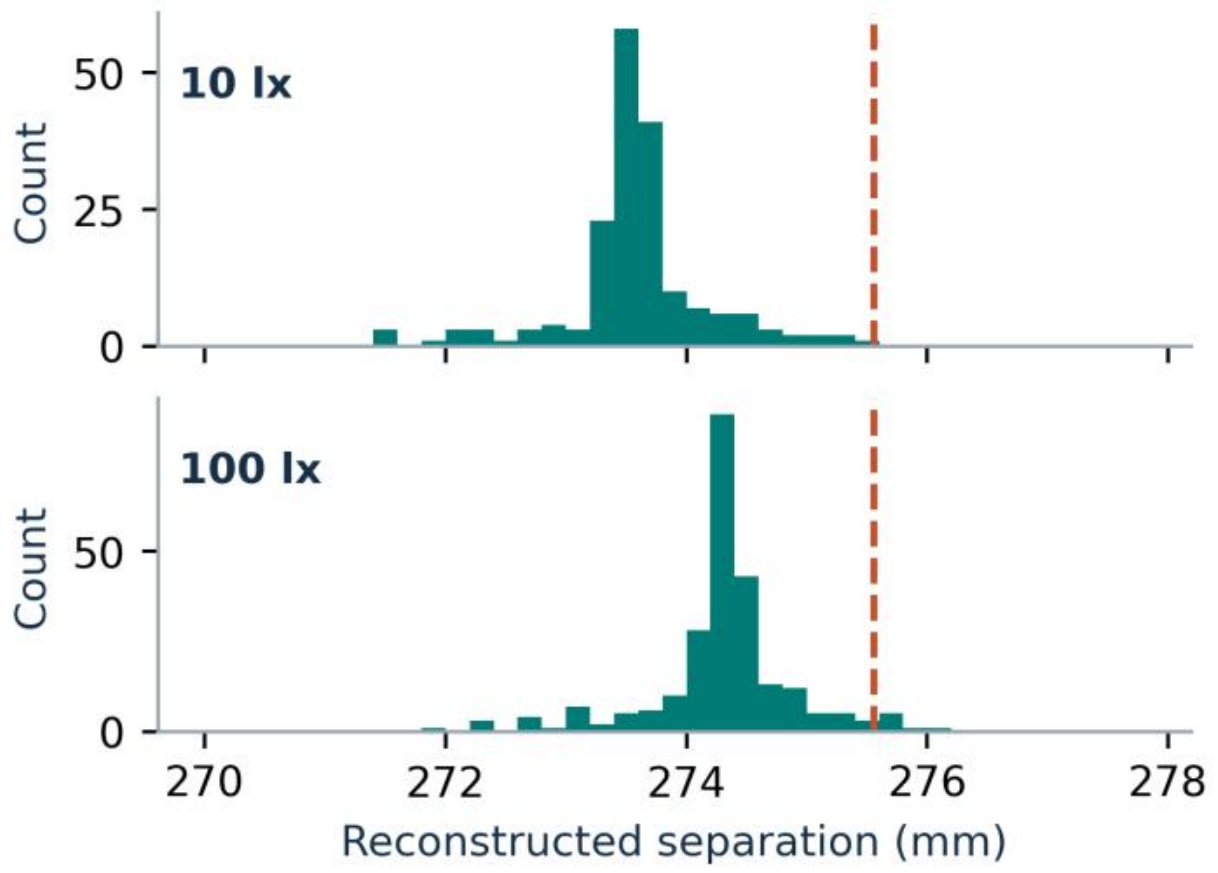

*Fig. 11. Distributions of reconstructed distances across windows at two illuminance levels. The dashed line marks the 275.56 mm reference spacing.*

TABLE V. Reconstructed distances for the independent two-dot target over all valid windows in each recording

| Illuminance | Mean ± standard deviation (mm) | Relative bias |
| --- | --- | --- |
| 10 lux | 273.584 ± 0.618 | -0.717% |
| 100 lux | 274.294 ± 0.593 | -0.459% |

Intersecting valid windows for our method and the fixed-initial-focal-length baseline in Section 4.4 left 182 and 236 windows. The baseline yielded mean distances of 266.42 and 270.89 mm, compared with 273.58 and 274.31 mm for our method. Changing only initialization to a focal length of 1680 px and zero distortion gave 268.94 and 272.34 mm. Randomizing only final monocular selection gave 270.14 and 273.39 mm. Both changes individually increased absolute bias in these data.

To separate the effects of center detection and observation selection, we combined the accumulated-frame (B) and density-peak (D) detectors of Section 4.3 with random (R) and proposed (S) selection. Here, R sampled eligible candidates without replacement at both the final monocular and stereo stages using seeds 42 and 11, respectively. All four combinations shared initialization and geometric checks.

Intersecting window indices across all four distance estimates retained 167 windows at 10 lux and 234 at 100 lux. We computed mean absolute error (MAE) by averaging the absolute difference between each reconstructed distance and 275.56 mm over these common windows. Runs with the same detector reused detections. Runtime sums the measured reading and detection time and the corresponding synchronization and calibration time, excluding distance measurement.

*TABLE VI. Comparison of two detectors and two selection methods. RMS measures the fit to selected stereo pairs (px), MAE measures distance error on common windows (mm), and time is in seconds.*

| **lux** | Method | Pairs | **RMS** | **MAE** | Time |
| --- | --- | --- | --- | --- | --- |
| 10 | BR | 50 | 0.425 | 2.039 | 83.4 |
| 10 | BS | 50 | 0.425 | 0.980 | 83.2 |
| 10 | DR | 50 | 1.076 | 6.941 | 192.1 |
| 10 | DS | 50 | 0.840 | 1.977 | 190.1 |
| 100 | BR | 9 | 1.144 | 2.935 | 73.7 |
| 100 | BS | 9 | 1.141 | 3.032 | 73.3 |
| 100 | DR | 50 | 1.062 | 0.662 | 186.5 |
| 100 | DS | 50 | 0.593 | 1.252 | 182.4 |
| 3000 | BR | 24 | 1.152 | — | 67.3 |
| 3000 | BS | 20 | 0.400 | — | 70.5 |
| 3000 | DR | 50 | 1.131 | — | 159.6 |
| 3000 | DS | 50 | 0.731 | — | 158.1 |

The accumulated-frame detector was faster in all three recordings (Table VI). With the proposed selection method, BS retained 50, 9, and 20 pairs, whereas DS reached the 50-pair cap in every recording. Detecting more complete grids expanded the candidate pool. Rankings by fitting residual and distance error differed.

At 10 lux, BS achieved the lowest distance MAE of 0.980 mm. With density peaks, the proposed selection reduced MAE from 6.941 to 1.977 mm. At 100 lux, DR achieved the lowest MAE of 0.662 mm, followed by DS at 1.252 mm. Both outperformed the two accumulated-frame combinations on this metric. A single fixed set of random seeds cannot establish a ranking of average accuracy across runs.

To assess sensitivity to missing observations, we divided each calibration sequence at 10 and 100 lux into ten equal time segments. Holding the offset fixed, we removed one corresponding segment from both streams at a time, recalibrated, and computed MAE over each run’s valid distance windows. With the same selection strategy, DS retained 50 pairs in every run at both levels. BS retained 24–50 and 5–9 pairs, respectively. Using 1% of the reference distance as an exploratory threshold, DS achieved MAE at or below this threshold in 9/10 runs at each level. BS did so in 10/10 and 3/10 runs, respectively. The runs share most observations, so these fractions describe only sensitivity to segment removal in these two recordings.

Over all valid windows in each independent validation recording, the full method yielded relative biases of −0.717% and −0.459%. Both means underestimated the reference distance. The evaluation covers only one reference length.

## V. CONCLUSION

We presented eStrobe-Stereo, an offline method that automatically estimates clock offset, camera intrinsics, and stereo extrinsics from a single stereo event recording without hardware synchronization. Periodically blinking dots supply geometric features. Full-screen white flashes at nonuniform intervals provide a shared time reference that reduces ambiguity across blinking cycles. We select monocular observations by residual and pose diversity and screen stereo pairs by cross-projection error. Operators can pause at different poses without following a prescribed trajectory or manually selecting frames.

The composite target reduced ambiguity in clock offset estimation, and the method accurately recovered injected second-scale shifts. Stereo RMS reprojection errors ranged from 0.593 to 0.840 px at 10, 100, and 3000 lux. In independent distance tests at 10 and 100 lux, the absolute relative bias in mean reconstructed spacing remained below 0.72% in both recordings. These results support the use of the estimated parameters for stereo 3D measurement under the tested conditions.

Future work will address clock drift in longer recordings and use an independent time reference and multiple reference lengths to assess absolute synchronization accuracy and reconstruction scale consistency.

## CODE AVAILABILITY

The implementation of eStrobe-Stereo, including the event-density peak detector, the offline calibration pipeline, and the browser-based target pages for the three excitation patterns, is available at https://github.com/Liao-cyber360/estrobe-stereo under the Apache License 2.0.